\documentclass{article}
\usepackage[preprint]{corl_2026} % arXiv: authors shown, no venue line
\usepackage[T1]{fontenc}
\usepackage{graphicx}
\usepackage{booktabs}
\usepackage{amsmath}

\newif\ifdraftmarks \draftmarksfalse
\newif\ifwithappendix \withappendixtrue % arXiv build: appendix attached after the references and pointers read "(Appendix A)"; \withappendixfalse = body and references only

\newcommand{\apppar}[1]{} % arXiv: no in-text appendix pointers, so the body stays at four pages

\title{DoomShift: How Much Adaptation Do World Models Need Under Domain Shift?}

\author{
  Rohan Nagabhirava\\
  Carnegie Mellon University\\
  Pittsburgh, PA, United States\\
  \texttt{rnagabhi@andrew.cmu.edu}
  \And
  Keerthana Chirumamilla\\
  Carnegie Mellon University\\
  Pittsburgh, PA, United States\\
  \texttt{kchiruma@andrew.cmu.edu}
  \And
  Changliu Liu\\
  Carnegie Mellon University\\
  Pittsburgh, PA, United States\\
  \texttt{cliu6@andrew.cmu.edu}
}

\begin{document}
\maketitle
\hypersetup{pdftitle={DoomShift: How Much Adaptation Do World Models Need Under Domain Shift?},pdfauthor={Rohan Nagabhirava, Keerthana Chirumamilla, Changliu Liu},pdfsubject={}}

%===============================================================================

\begin{abstract}
World models have become capable simulators, but they are evaluated almost exclusively on held-out rollouts from the domain they were trained on.
A small domain shift, such as a new map of the same game, lighting, textures or enemies, can make their outputs drift even when the underlying physics and game engine are unchanged.
With DoomShift, a controlled version of this shift in Doom, we measure what breaks and how much adaptation is needed to repair it.
We train three diffusion backbones, initialized from pretrained diffusion image models, on four Doom maps and evaluate them on 13 unseen maps.
All three preserve their response to controls but fail to reproduce the new scene: scene PSNR drops by 2.8--3.3~dB and LPIPS rises by 0.126--0.145 across the three backbones.
This consistent gap shows that action-conditioned behavior transfers more reliably than scene appearance, independent of architecture or model scale.
Yet the lost appearance is relatively cheap to recover: rank-16 adapters trained on only eight episodes with 2\% of the original training updates recover 72--76\% of the LPIPS rise and about half of the lost PSNR.
Together, these results suggest that adapting a world model to a new environment may require restoring the scene's appearance rather than relearning the underlying game.
\end{abstract}


%===============================================================================

\section{Introduction}
\label{sec:intro}

World models learned from recorded play now render whole games in real time, predicting each update to the world from the player's actions in place of complex, hand-crafted game engines~\citep{valevski2024gamengen,alonso2024diamond,he2025matrixgame2}.
However, they are only scored against ground truth on held-out rollouts from their training environment~\citep{valevski2024gamengen,alonso2024diamond,po2026multigen}: none has been shown to generalize to a new environment in the same game.

A learned simulator is useful only where it is faithful and an agent or a robot moving to a new room, level or workspace needs to know how much of its world model still holds and the cost of fixing the rest.
Game worlds let us pose this question with the engine held fixed and only the environment changed: a new map of the same game preserves the physics and the controls exactly and only the layout, textures and lighting differ.
Yet unchanged dynamics alone do not guarantee a faithful render: pretrained video and world models are typically moved to a new domain only through a further full fine-tune~\citep{gao2025adaworld} or a dedicated adapter on the frozen backbone~\citep{rigter2024avid} and a model trained on a handful of maps tends to fall back on the appearance it already knows once the surroundings change.
Pretraining one model on every map a deployment might meet is never complete and training a separate model per map from scratch is prohibitively costly. We therefore explore what it takes to close the domain gap that opens when a world model meets a shift in which the underlying physics and game engine are exactly the same and only the surroundings, scenario or scene change: what the model retains, what it loses and how few episodes and updates recover the rest.

\begin{figure}[t]
\centering
\includegraphics[width=\linewidth,height=1.56in,keepaspectratio]{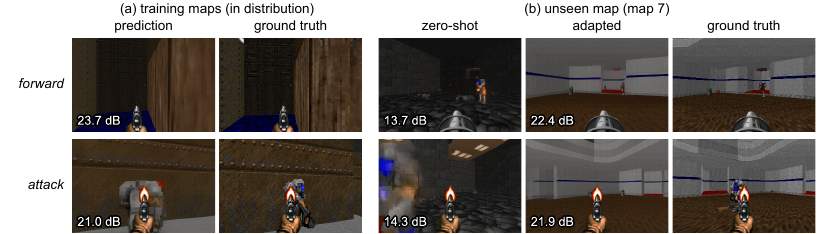}
\caption{\textbf{Zero-shot vs.\ adapted world models under domain shift.} (a) On training maps, the prediction is close to the ground truth; (b) on an unseen map, it is not, until adapted on eight episodes.}
\label{fig:teaser}
\end{figure}

In short, a world model moved to a new map keeps playing the game but draws the wrong world and a small adapter trained on eight episodes draws the map back (Figure~\ref{fig:teaser}). Our contributions:
\begin{itemize}\setlength{\itemsep}{0pt}
\item We introduce DoomShift, a benchmark that isolates a scene shift: 17 Doom maps share the same physics and game engine and differ only in their surroundings, with four maps for training and 13 held out. We release the recordings, models, decoders and adapters.
\item We show that a scene shift breaks appearance, not control: across three diffusion backbones, the models keep their response to controls on the unseen maps while their perceptual error (LPIPS) roughly doubles and their scene PSNR drops 2.8--3.3~dB (Table~\ref{tab:unseen}).
\item We measure how much adaptation repairs the shift: a standard LoRA adapter trained on eight episodes of an unseen map recovers 72--76\% of the lost perceptual quality and roughly half of the lost PSNR, using only 2\% of the original training updates (Table~\ref{tab:unseen}).
\end{itemize}

%===============================================================================

\section{Related work}
\label{sec:related}

\textbf{Game world models.} Our work is most closely related to diffusion models that simulate a game from the player's actions: GameNGen runs Doom inside a diffusion model~\citep{valevski2024gamengen}, DIAMOND learns Atari and Counter-Strike in pixel space~\citep{alonso2024diamond}, Matrix-Game~2 scales the recipe to open worlds~\citep{he2025matrixgame2} and MultiGen trains a single Doom model across 100 procedurally generated maps~\citep{po2026multigen}. We build on GameNGen's backbone and training procedure and evaluate on maps the model never saw.

\textbf{Generalization of world models.} Two domain shifts are common for world models: a change in dynamics or a change in only the scene while the physics and engine are unchanged. Most evaluations test the first: world models have been evaluated on a new robot~\citep{chen2026xeworld}, game~\citep{rigter2024avid} or simulator~\citep{gao2025adaworld}, where the dynamics change along with the scene. For indoor navigation, Pathdreamer is evaluated in buildings not seen during training~\citep{koh2021pathdreamer}, the closest analogue to an unseen map, but its scenes are static and it does not study adaptation. Doom maps have been held out, but only to test the agents that play them~\citep{lample2017arnold,wydmuch2018vizdoom} and game world models that do show new scenes generate them from an image, with no recorded frames to score against~\citep{tong2026scope,bruce2024genie}. To our knowledge, no published game world model has been scored against recorded frames on held-out maps of its own game.

\textbf{Adaptation.} Pretrained video and world models are adapted to a new domain with a small adapter on a frozen backbone, as in AVID~\citep{rigter2024avid} and Vista~\citep{gao2024vista}, or with a short full fine-tune, as in AdaWorld~\citep{gao2025adaworld}. We use low-rank adaptation (LoRA)~\citep{hu2022lora} for its efficiency. None of these works reports what adapting to one new scene costs in episodes and updates, which is what we measure.

%===============================================================================

\section{Method}
\label{sec:bench}

\textbf{Data.} We collect the data by running the Arnold agent~\citep{lample2017arnold} through ViZDoom~\citep{kempka2016vizdoom} deathmatches. Arnold ships with 17 Doom maps; each has its own layout, textures and lighting. For every episode, we let Arnold play against eight bots for up to 150 seconds. We record every tic, the engine's 1/35~s simulation step, capturing a 320$\times$240 frame and the 19 buttons the engine executed. Four maps (2 to 5) are our training maps: we train on 500 episodes of each and score on 25 further validation episodes per map (512 windows). The other thirteen maps (1, 6 to 17) are never trained on: we record 24 new episodes on each, train adapters on eight and hold out eight (256 windows) for scoring. In total we collect 2,412 episodes, about 96 hours of play, 12.1 million frames and 1.8~TB of recordings.

\textbf{Models and training.} We choose three pretrained backbones: the SD~1.4 U-Net~\citep{rombach2022ldm} (860M parameters) as the reference, following GameNGen~\citep{valevski2024gamengen}; PixArt-$\alpha$~\citep{chen2023pixart} (a 628M transformer in the same latent space) to see the effect of a different architecture; and SD~3.5 Medium~\citep{esser2024sd3} (a 2.27B MMDiT with 16-channel latents) to see the effect of a larger model.

\begin{figure}[!ht]
\centering
\includegraphics[width=\linewidth,height=1.5in,keepaspectratio]{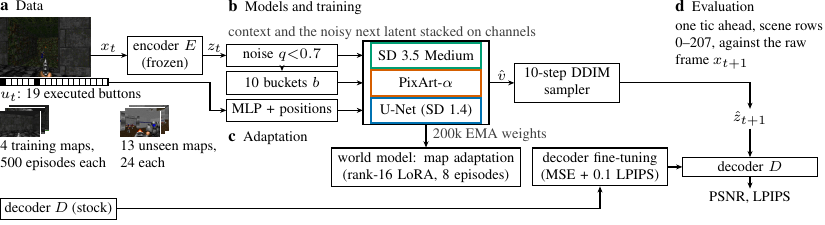}
\caption{\textbf{Method overview.} (a) Data, (b) models and training, (c) adaptation and decoder fine-tuning, (d) evaluation against the raw frame.}
\label{fig:method}
\end{figure}

We turn all three models into next-tic world models under one shared recipe (Figure~\ref{fig:method}). We give each model 32 context tics so it can see motion, train with $v$-prediction~\citep{salimans2022progressive}, minimizing $\mathrm{E}\,\|v_\theta(z_\tau, \tau, \mathbf{c}, a) - v\|^2$ with $v = \sqrt{\bar\alpha_\tau}\,\epsilon - \sqrt{1-\bar\alpha_\tau}\,z_0$ for the next latent $z_0$, its noised version $z_\tau$, the 32 context latents $\mathbf{c}$ and the buttons $a$ executed on those 32 tics, for stable training across noise levels and add context noise augmentation as in GameNGen~\citep{valevski2024gamengen}, with a noise level $q<0.7$ embedded as one of 10 buckets, so the model tolerates its own rollout errors. We train each backbone for 200k updates at batch size 32, keep an EMA at 0.9999 in fp32 and sample with 10-step DDIM~\citep{song2021ddim}, which we found to be a strong balance between quality and efficiency\apppar{app:protocol}.

\textbf{Metrics.} We score the part of each frame that shows the world (rows 0 to 207) and leave out the HUD rows below it, which do not change with the map.

For accuracy, we compute PSNR against the raw frame and for realism, LPIPS~\citep{zhang2018lpips}. The \emph{turn-response} score measures control: we flip the turn direction of the last action and count the fraction of windows in which the predicted view's horizontal shift from the last context frame reverses direction. The score is 0 for a model that ignores actions and 0.89 for a perfect model, because in 11\% of windows the recorded turn moves the view too little to measure in one tic\apppar{app:protocol}.

\textbf{Decoder fine-tuning.} As in GameNGen~\citep{valevski2024gamengen}, we fine-tune each backbone's decoder on training-map frames with the encoder frozen, adding an LPIPS term to the loss (MSE plus 0.1~LPIPS); it stays frozen during adaptation and never sees an unseen map. This raises the scene reconstruction from 26.9 to 28.4~dB for the SD~1 decoder, which the U-Net and PixArt-$\alpha$ share and from 30.0 to 31.8~dB for the SD~3.5 decoder\apppar{app:protocol}. On the unseen maps, the SD~1 decoder reaches a median of 27.3~dB.

\textbf{Adaptation.} For each unseen map we adapt each backbone's EMA weights with rank-16 LoRA~\citep{hu2022lora} on its attention layers~\citep{gao2024vista} and train its action and input embeddings in full~\citep{xie2023difffit}, in total 0.49, 4.1 and 1.8\% of the U-Net, PixArt-$\alpha$ and SD~3.5 parameters.
We train on eight episodes of the map at batch size 32 and score on its eight held-out episodes at 0 to 8k updates. A single episode gave 75--101\% of the gain of sixteen\apppar{app:perarena-adapt}. We choose eight episodes to ensure data is not a limiting factor.
We report 4k updates throughout, 2\% of the pretraining updates and $\sim$1\% of its compute, which gives 96\% of the gain at 8k.
As a baseline, we fine-tune the full U-Net on the same episodes.

\begin{table}[t]
\centering\footnotesize
\caption{\textbf{Zero-shot vs.\ adapted results on training and unseen maps.} Medians over each row's maps. Map difficulty: terciles of the U-Net's zero-shot LPIPS. Recovered: median over maps of \mbox{$(M_{4k} - M_0)/(M_{\mathrm{tr}} - M_0)$}; $M$: PSNR or LPIPS, 0: zero-shot, 4k: after 4k updates, tr: training.}
\label{tab:unseen}
{\footnotesize\setlength{\tabcolsep}{2.6pt}% generated by paper/make_raw_figures.py: Tables 1 and 2 merged; raw scene reads one tic
% ahead through each backbone's fine-tuned decoder; training maps pooled over the validation windows,
% unseen maps as medians (groups: terciles of the zero-shot LPIPS rise); directional at 0 from the
% pooled directional reads and at 4k from the adapter runs' guard rows (medians over maps);
% recovered: shares per map at 4k, then the median; budget: the first grid read recovering half of the
% map's LPIPS rise over its backbone's in-distribution level
\begin{tabular}{lrrrrrrrr}
\toprule
& \multicolumn{2}{c}{PSNR (dB) $\uparrow$} & \multicolumn{2}{c}{LPIPS $\downarrow$} & \multicolumn{2}{c}{Turn-response $\uparrow$} & \multicolumn{2}{c}{Recovered (\%)} \\
\cmidrule(lr){2-3}\cmidrule(lr){4-5}\cmidrule(lr){6-7}\cmidrule(lr){8-9}
Model, maps & 0 & 4k & 0 & 4k & 0 & 4k & PSNR & LPIPS \\
\midrule
SD 1.4 U-Net, training maps & 25.20 &  & 0.158 &  & 0.855 &  &  &  \\
unseen maps (all 13) & 22.30 & 23.60 & 0.303 & 0.210 & 0.809 & 0.840 & 48 & 72 \\
unseen easy (7, 9, 10, 11) & 23.38 & 24.92 & 0.255 & 0.170 & 0.836 & 0.863 & 173 & 87 \\
unseen medium (6, 8, 12, 14, 15) & 22.80 & 23.98 & 0.303 & 0.210 & 0.809 & 0.828 & 48 & 68 \\
unseen hard (1, 13, 16, 17) & 21.65 & 22.56 & 0.391 & 0.233 & 0.768 & 0.838 & 29 & 65 \\
full fine-tune (all 13) & 22.30 & 23.98 & 0.303 & 0.184 & 0.809 & 0.852 & 54 & 88 \\
\midrule
PixArt-$\alpha$, training maps & 25.18 &  & 0.159 &  & 0.842 &  &  &  \\
unseen maps (all 13) & 22.38 & 23.67 & 0.285 & 0.204 & 0.793 & 0.844 & 47 & 76 \\
\midrule
SD 3.5 Medium, training maps & 25.38 &  & 0.126 &  & 0.840 &  &  &  \\
unseen maps (all 13) & 22.09 & 23.83 & 0.262 & 0.166 & 0.805 & 0.832 & 48 & 76 \\
\bottomrule
\end{tabular}
% U-Net full fine-tune (all 13): maps 1, 6, 7, 8, 9, 10, 11, 12, 13, 14, 15, 16, 17; decoder sha256:21b26edf65b301e0685b3b24ddbe29e379a6c2f54ac60b9c516e8f635b38f646, reads raw, 13 maps; against the adapter's 23.60 dB / 0.210 and 72 percent (LPIPS) / 48 percent (PSNR) recovered on the same maps 1, 6, 7, 8, 9, 10, 11, 12, 13, 14, 15, 16, 17, budget 250; zero-shot of maps 1, 6, 7, 8, 9, 10, 11, 12, 13, 14, 15, 16, 17 from the U-Net LoRA's step 0 (the same checkpoint and windows); budget grid starts at 4k: ${\le}$4k means reached by 4k, the rule cannot resolve finer
% PixArt-$\alpha$ LoRA (all 13): maps 1, 6, 7, 8, 9, 10, 11, 12, 13, 14, 15, 16, 17; decoder sha256:21b26edf65b301e0685b3b24ddbe29e379a6c2f54ac60b9c516e8f635b38f646, reads raw, 13 maps; full grid (every read 0 to 8k) on maps 1, 6, 7, 8, 9, 10, 11, 12, 13, 14, 15, 16, 17
% SD 3.5 LoRA (all 13): maps 1, 6, 7, 8, 9, 10, 11, 12, 13, 14, 15, 16, 17; decoder sha256:a8d22f2af42b10dd322ce0fa823403cedbe350b6375150d2e9a22a600add1d05, reads raw, 13 maps; budget at the first point of its grid for maps 9 (50), where the rule cannot resolve finer; full grid (every read 0 to 8k) on maps 1, 6, 7, 8, 9, 10, 11, 12, 13, 14, 15, 16, 17
}
\end{table}

%===============================================================================

\section{Results}
\label{sec:results}

\textbf{Zero-shot evaluation on unseen maps.}
On unseen maps, the models preserve control but fail to reproduce the new scene (Table~\ref{tab:unseen}).
Turn-response scores remain close to those on the training maps (0.79--0.81 vs.\ 0.84--0.86), while scene PSNR drops by 2.8--3.3~dB and LPIPS roughly doubles.
Every unseen map has worse LPIPS than every training map\apppar{app:distance}.
The rollouts show the same pattern: weapon position, motion and turning remain consistent, but walls, floors and textures are often replaced by appearances learned from the training maps (Figure~\ref{fig:teaser}).
This holds across the U-Net, PixArt-$\alpha$ and SD~3.5, so the failure is not specific to one architecture or model scale.

\begin{figure}[t]
\centering
\includegraphics[width=\linewidth,height=1.75in,keepaspectratio]{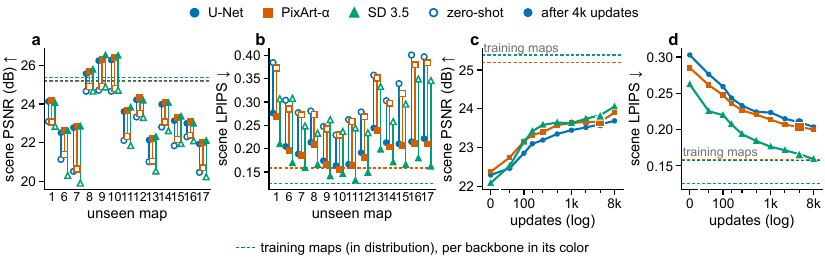}
\caption{\textbf{Zero-shot vs.\ adapted results per unseen map.} (a, b) Scene PSNR and LPIPS, zero-shot (open) and after 4k adaptation updates (filled). (c, d) Median statistics against adapter updates.}
\label{fig:adapt}
\end{figure}

\textbf{Adaptation cost.}
Adaptation primarily repairs the scene rather than the model's response to actions (Table~\ref{tab:unseen}, Figure~\ref{fig:adapt}).
After 4k updates on eight episodes, the adapters recover 72--76\% of the LPIPS rise and about half of the lost PSNR (above 100\% where a map passes the training-map level), while turn-response scores change only slightly.
The map's textures, colors and lighting return (Figure~\ref{fig:teaser}) without substantially changing the already-preserved control behavior.

Most of this recovery happens early: half of the LPIPS rise is recovered within a median of 150--250 updates\apppar{app:perarena-adapt}, and extending training to 8k provides little additional gain.
Full U-Net fine-tuning recovers more of the LPIPS rise (88\% vs.\ 72\%), but requires 205$\times$ more trainable parameters and a 48 instead of a 16~GB GPU, and causes 2.7$\times$ more forgetting on the training maps (1.08 vs.\ 0.40~dB).
%===============================================================================

\section{Conclusion}
\label{sec:limits}

DoomShift shows that under domain shift, world models largely preserve control but lose the appearance of the new scene. Across three diffusion backbones, lightweight LoRA adaptation on only eight episodes restores much of this lost perceptual quality without relearning the game dynamics.

\textbf{Limitations.} We study one game, evaluate one tic ahead, and measure only basic control.
\label{body-end}

%===============================================================================

\clearpage

{\hyphenpenalty=10000\exhyphenpenalty=10000\sloppy\bibliography{refs}}

\ifwithappendix
\clearpage
\appendix

{\centering\Large\bfseries Appendix\par}
\vspace{0.6em}

\section{Dataset}
\label{app:data}

\textbf{Actions.} The action on each tic is the set of buttons held on it, written as a 19-bit on/off vector: move forward and back, turn left and right, strafe left and right, attack, run and crouch, plus ten weapon-select buttons. Several buttons can be held at once, so the model reads the vector itself rather than an index into a fixed list of actions.

\textbf{Windows.} A window is 32 consecutive context tics plus the target tic, all within one life on one map, so a death ends a window. Each held-out episode on an unseen map contributes 32 windows, and the adaptation and held-out episodes never overlap.

\section{Model and training details}
\label{app:protocol}

\textbf{Action conditioning.} We embed each context tic's button vector with a two-layer MLP and add a learned position embedding, giving 32 action tokens. They take the place of the text tokens: in cross-attention for the U-Net and PixArt-$\alpha$, and in joint attention for SD~3.5.

\textbf{Context frames.} We stack the 32 context latents with the noisy target along the channel axis and widen the input projection to take them. The new context weights start at zero, so training begins from the pretrained image model and learns to use the context from there.

\begin{table}[ht]
\centering\footnotesize\setlength{\tabcolsep}{3pt}
\caption{The three backbones under the shared recipe.}
\label{tab:recipe}
\begin{tabular}{lccc}
\toprule
 & SD 1.4 U-Net & PixArt-$\alpha$ 512 & SD 3.5 Medium \\
\midrule
Architecture & U-Net & DiT & MMDiT \\
Parameters & 860M & 628M & 2.27B \\
Latent & $4\times32\times40$ & $4\times32\times40$ & $16\times32\times40$ \\
Action tokens enter through & cross-attention & cross-attention & joint attention \\
\bottomrule
\end{tabular}
\end{table}

\textbf{Context noise.} During training, each example draws one noise level $q$ uniformly from $[0, 0.7]$ and corrupts all 32 context latents $c$ to $\sqrt{1-q}\,c+\sqrt{q}\,\epsilon$, where $q=1$ would be pure noise. The level is discretised into 10 equal-width noise buckets ($[0, 0.07)$, $[0.07, 0.14)$, and so on up to 0.7), and a learned embedding of the bucket conditions the model, so it knows how corrupted its context is. Following GameNGen, this teaches the model to tolerate imperfect context, such as its own predicted frames fed back during a rollout. At evaluation the context is the recorded frames, so it is clean and the bucket is 0.

\textbf{Optimisation.} We use a 1,000-step linear noise schedule ($\beta$ from $10^{-4}$ to 0.02) and AdamW at a learning rate of $5\times10^{-5}$ after 2,000 warmup updates, with no weight decay and gradient clipping at 1.0. Training runs in bf16 mixed precision over fp32 weights, with seed 0. The 200k updates cover about two thirds of one pass over the 9.66M training windows and take about 31 hours for the U-Net on one RTX A6000.

\textbf{Sampler.} As the number of DDIM steps increases, the predicted frames become sharper: LPIPS improves from 0.272 at 4 steps to 0.186 at 10 and 0.162 at 50 (U-Net, training maps). PSNR barely changes (22.35, 22.29 and 22.04~dB), as GameNGen also found~\citep{valevski2024gamengen}. With fewer steps the prediction moves toward the average of the possible next frames, which is blurrier~\citep{alonso2024diamond} but minimises squared error, so PSNR does not penalise it. We use 10 steps as a balance between performance and speed.

\textbf{Decoder.} We fine-tune the SD~1 decoder for a fixed budget of 4 hours on one A6000, which gives 3,486 updates at a learning rate of $10^{-5}$ and batch size 24. With MSE alone, the decoder sharpens the HUD but triples the full-frame LPIPS by blurring the scene, which is why we add the LPIPS term.

\textbf{Adaptation.} LoRA covers every attention projection of the frozen backbone. The action MLP, the input projection and the noise-bucket embedding train in full, because they are the parts we added for this task and pretraining never saw them. Adapters train at a learning rate of $10^{-4}$ and are scored at 0, 50, 100, 150, 250, 500, 1k, 2k, 4k and 8k updates. A U-Net adapter reaches 4k updates in 1.1 hours on a 16~GB RTX A4000. The full fine-tune trains at $2\times10^{-5}$ on a 48~GB A6000 and takes a median of 0.8 hours to reach 4k.

\section{Evaluation metrics}
\label{app:turn}

\textbf{Turn-response.} Turn-response tests whether flipping the turn direction flips the predicted motion. We use windows whose last action holds exactly one of turn left and turn right and no strafe, 128 per map. We predict each window twice from the same context and the same noise (DDIM with $\eta=0$), once with the recorded buttons and once with turn left and turn right swapped, so the two predictions differ only in the action. For each prediction we estimate the horizontal shift of the view from the last context frame, as the peak of a normalised cross-correlation over shifts of up to 32 pixels, refined to sub-pixel precision, on rows 48 to 120, above the weapon and away from the HUD. One tic of turning moves the view 5 to 20 pixels, and we count a shift under one pixel as no motion. The score is the fraction of windows whose shift reverses direction under the swap. On the ground-truth next frames, the shift goes in the recorded direction in 0.885 of the training-map windows and 0.892 of the unseen-map windows, which sets the 0.89 ceiling.

\section{Additional results}
\label{app:perarena-adapt}

\textbf{The loss is in the scene.} The HUD is the same on every map and the scene is not. Zero-shot, the U-Net's scene rows fall 2.9~dB (from 25.2 to a median of 22.3) while its HUD rows fall only 0.2~dB (from 29.7 to 29.5): the model loses the part of the frame that changed. The loss is also concentrated. One predicted frame in five on the unseen maps has LPIPS above 0.4, against one in 73 on the training maps, and such frames make up 32 to 59\% of the windows on maps 16, 17, 13 and 1, while seven maps stay below 10\%.

\textbf{The loss is not in the decoder.} The decoder reconstructs the unseen maps at a median of 27.3~dB, close to its 28.6~dB on the training maps and far above the 22.3~dB the model reaches, so the gap comes from the prediction and not from decoding.

\textbf{Sensitivity of the adaptation.} The adapter results change little with the run's settings. A second training seed moves the 4k scene PSNR by 0.02 to 0.06~dB (maps 6, 7, 8 and 16), and raising the learning rate from $10^{-4}$ to $3\times10^{-4}$ or $5\times10^{-4}$ changes it by no more than that (maps 12 and 16). The single-episode comparison in the main text used maps 7, 8, 12 and 16, chosen before the runs, and was scored against the decoded ground truth with the stock decoder, which removes decoder error from the comparison.

\clearpage
\section{Per-map results}
\label{app:perarena}

\begin{table}[h]
\centering\scriptsize\setlength{\tabcolsep}{3pt}
\caption{SD~1.4 U-Net per map, zero-shot (0) and after 4k adapter updates (4k). Recovered: the share of the map's zero-shot gap to the training maps that is closed at 4k; above 100\% the map ends better than the training-map level, as maps 8 to 10 do in PSNR because they start close to it. Budget: the first scored update count at which the map recovers half of its LPIPS rise.}
\label{tab:perarena}
\begin{tabular}{rccccccc}
\toprule
& \multicolumn{2}{c}{Scene PSNR (dB)} & \multicolumn{2}{c}{LPIPS} & Turn-response & Recovered (\%) & \\
\cmidrule(lr){2-3}\cmidrule(lr){4-5}
Map & 0 & 4k & 0 & 4k & zero-shot & LPIPS / PSNR & Budget \\
\midrule
2--5 (training) & 25.20 & & 0.158 & & 0.79--0.91 & & \\
\midrule
1 & 23.09 & 24.13 & 0.385 & 0.276 & 0.73 & 48 / 49 & 8k \\
6 & 21.13 & 22.51 & 0.304 & 0.205 & 0.82 & 68 / 34 & 250 \\
7 & 20.51 & 22.77 & 0.277 & 0.189 & 0.80 & 74 / 48 & 150 \\
8 & 24.65 & 25.57 & 0.281 & 0.214 & 0.85 & 55 / 168 & 4k \\
9 & 24.71 & 26.24 & 0.248 & 0.174 & 0.86 & 82 / 312 & 250 \\
10 & 24.65 & 26.27 & 0.229 & 0.164 & 0.81 & 92 / 298 & 150 \\
11 & 22.11 & 23.60 & 0.263 & 0.167 & 0.85 & 92 / 48 & 150 \\
12 & 23.32 & 24.21 & 0.279 & 0.191 & 0.81 & 72 / 48 & 250 \\
13 & 21.00 & 22.13 & 0.358 & 0.244 & 0.77 & 57 / 27 & 2k \\
14 & 22.80 & 23.98 & 0.303 & 0.213 & 0.73 & 62 / 49 & 1k \\
15 & 21.83 & 23.13 & 0.340 & 0.210 & 0.82 & 71 / 39 & 250 \\
16 & 22.30 & 23.00 & 0.401 & 0.215 & 0.82 & 77 / 24 & 100 \\
17 & 20.46 & 21.92 & 0.397 & 0.222 & 0.79 & 73 / 31 & 250 \\
\bottomrule
\end{tabular}
\end{table}

\begin{figure}[ht]
\centering
\includegraphics[width=\linewidth,height=3.0in,keepaspectratio]{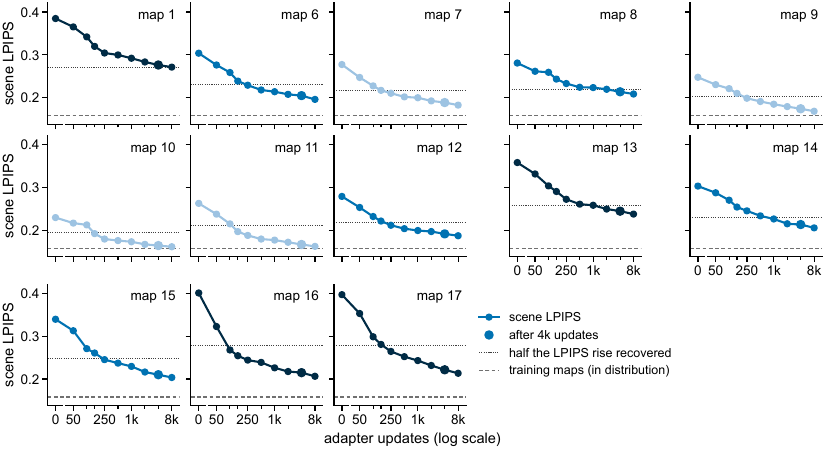}
\caption{Scene LPIPS on each unseen map from 0 to 8k adapter updates (large mark: 4k), with the half-recovery threshold that defines the budget (dotted) and the training-map level (dashed). Most maps recover most of their loss within the first few hundred updates. U-Net, seed 0, fine-tuned decoder, 256 held-out windows per map.}
\label{fig:adapt-arenas}
\end{figure}

\fi

\end{document}